\documentclass[10pt,twocolumn,letterpaper]{article}

\usepackage[pagenumbers]{cvpr}   

\usepackage{amsfonts}
\usepackage{amsthm}
\usepackage{mathrsfs}

\usepackage{multirow}
\usepackage{makecell}
\usepackage{threeparttable}

\usepackage{algorithm}
\usepackage{algorithmic}
\usepackage[table]{xcolor}
\usepackage{textcomp}
\usepackage{graphicx}

\graphicspath{{../figs/}{figs/}}

\usepackage{microtype}

\definecolor{cvprblue}{rgb}{0.21,0.49,0.74}
\usepackage[pagebackref,breaklinks,colorlinks,allcolors=cvprblue]{hyperref}

\title{Beyond Encoder Tokens: Learning Query Prefixes for Autoregressive Editing}

\author{
Shawn Chen\textsuperscript{2,\thanks{Equal contribution.}}, 
Dongyang Jin\textsuperscript{2,*}, 
Yancheng Bai\textsuperscript{2}, 
Rui Lan\textsuperscript{2}, 
Qingfeng Shi\textsuperscript{2} \\ 
Mingzhe Zheng\textsuperscript{3}, 
Lei Sun\textsuperscript{2},
Xiangxiang Chu\textsuperscript{2}, 
Ryan Xu\textsuperscript{2}, 
Chuanfu Shen\textsuperscript{1,
\thanks{Corresponding author.}}
\\[2pt]
\textsuperscript{1}University of Electronic Science and Technology of China
\\[2pt]
\textsuperscript{2}Amap, Alibaba Group
\\[2pt]
\textsuperscript{3}The Hong Kong University of Science and Technology
}

\begin{document}
\maketitle

\begin{abstract}
Autoregressive (AR) models have shown strong scalability and promise for unified multimodal generation, yet extending them to image editing remains challenging. 
Existing methods typically prepend discrete VQ tokens or visual foundation model (VFM) features as conditioning prefixes. 
Both choices inherit the bidirectional dependency structure of an encoder, while the AR backbone decodes under a fixed causal order. 
Whether the prefix would also benefit from a causal dependency has rarely been tested directly. 
Through a controlled comparison under the same token budget, we find that causally ordered learnable queries outperform both an encoder prefix and bidirectional queries in fidelity and consistency. 
Building on this finding, we propose \textbf{LePA}, a \textbf{Le}arnable query \textbf{P}refix method for \textbf{A}utoregressive image editing. LePA uses learnable queries that read source-image and instruction features under a causal order among themselves, yielding a compact semantic prefix. It then refines the prefix by repeatedly passing it through shared Transformer blocks and aggregates the intermediate query states with adaptive exit weights. 
LePA can be applied to both next-token and next-set AR paradigms without modifying backbone architectures. 
Extensive experiments across controllable generation and instruction editing benchmarks show that LePA consistently improves conditional consistency over prior prefilling methods in both paradigms, demonstrating the benefit of our learned query prefixes for autoregressive decoding. 
All the code will be released. 
\end{abstract}

\section{Introduction}

Recent advances in large-scale generative models have substantially expanded the capabilities of image synthesis and editing~\cite{sdxl,han2025infinity,llamagen,var,controlnet,instructpix2pix}. Diffusion models have achieved strong controllability through flexible conditioning interfaces~\cite{ddpm,dit}, while autoregressive (AR) models offer favorable scalability and compatibility with unified multimodal architectures~\cite{llamagen,var,lumina-mgpt,zhuang2025vargpt}. Advances in visual tokenization and AR backbone design have further made AR generation increasingly competitive with diffusion-based approaches. 

\begin{figure}[!t]
\centering
\includegraphics[width=1.0\columnwidth]{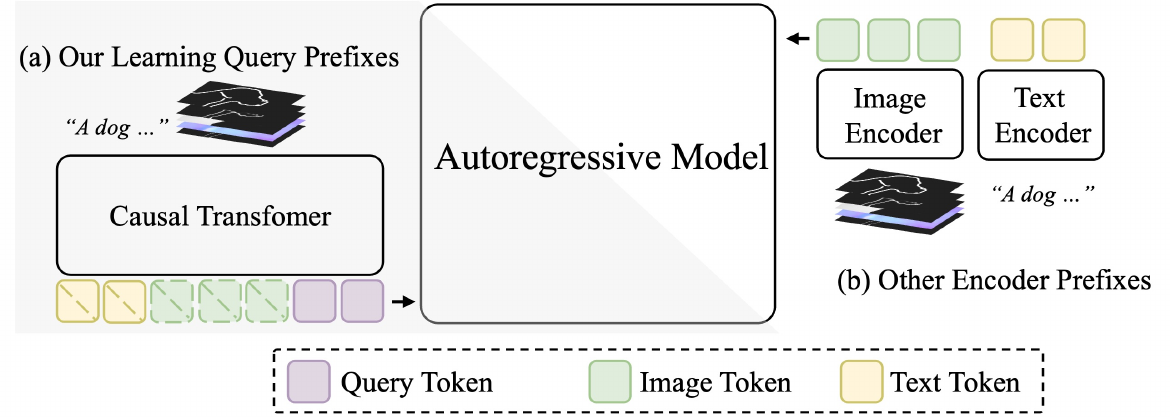}
\caption{
(a) LePA learns compact query prefixes as conditioning for AR decoding.
(b) Prior methods directly prepend dense encoder tokens as the prefix.
}
\label{fig:outline}
\end{figure}

Despite this progress, extending autoregressive models to general image editing remains challenging. 
Compared with diffusion-based editing methods~\cite{instructpix2pix,controlnet,controlnet++,unicontrol}, existing AR approaches still fall short in semantic controllability and general editing performance. 
For autoregressive image editing, the challenge is not merely to inject source-image information, but to organize it into a conditioning form that better serves downstream autoregressive generation. A good editing condition should preserve source-image content and capture instruction-relevant semantics. 
However, as illustrated in Figure~\ref{fig:outline}, existing methods typically rely on dense encoder tokens, such as discrete VQ tokens or generic visual features, as conditioning prefixes~\cite{mu2025editar,jin2025semantic}.
VQ tokens may provide insufficient semantic abstraction for complex editing~\cite{xu2025scalar,jin2025semantic}, and both follow the bidirectional dependency structure of the encoder that produced them. 

The AR backbone, in contrast, decodes under a fixed causal order, yet whether the prefix would benefit from a causal dependency as well has rarely been tested directly~\cite{ge2023seed,sun2024emu,wang2025selftok}. We examine this question by letting learnable queries read the encoder features, so that the order among the queries can be controlled, and find that the order matters. Under the same 256-token budget, bidirectional queries improve FID but do not consistently improve conditional consistency, whereas causally ordered queries improve both fidelity and consistency (Table~\ref{tab:prefix_design}). 

The prefix can also be refined after it is built. Perceiver~\cite{jaegle2021perceiver}, Slot Attention~\cite{locatello2020object}, and looped Transformers~\cite{dehghani2018universal,saunshi2025looptransformer} refine their representations by applying the same weights repeatedly, and we find that the query prefix benefits from such refinement as well. Passing it through the same three blocks up to four times improves both FID and SSIM over a single pass without adding parameters (Table~\ref{tab:layer_loop_ablation}), while end-to-end latency stays on par with SCAR (Table~\ref{tab:efficiency}). 

Motivated by these findings, we propose \textbf{LePA}, a learnable query prefix method for autoregressive image editing. LePA contains two key components. First, \textbf{Semantic Causal Query Learning} transforms source-image and instruction features into compact query prefixes built under a causal order among the queries. Second, \textbf{Loop Prefix Refinement} recurrently updates these prefixes through shared Transformer blocks and adaptively aggregates intermediate refinement states. Together, these components turn static encoder-feature prefilling into a generation-aware conditioning process for more accurate and controllable editing. 

Our contributions are summarized as follows:

\begin{itemize}
\item We propose \textbf{LePA}, a learnable query prefix method that supports both next-token and next-set AR models without modifying their backbone architectures. 
\item We show that causal query prefixes outperform both an encoder prefix and bidirectional queries in fidelity and conditional consistency. Building on this finding, we introduce \textbf{Semantic Causal Query Learning} to transform source-image and instruction features into causally structured query prefixes, together with \textbf{Loop Prefix Refinement} to recurrently refine these prefixes through shared Transformer blocks without adding parameters and adaptively aggregate intermediate states. 
\item Extensive experiments on controllable generation and instruction editing show that LePA consistently improves conditional consistency over prior prefilling methods in both the next-token and next-set paradigms. 
\end{itemize}

\section{Related Work}

\subsection{Image Generation and Editing}
Diffusion models~\cite{ddpm,ldm,dit} dominate controllable generation and instruction-based editing, typically injecting conditions through cross-attention or lightweight adapters~\cite{controlnet,t2i-adapter,unicontrol,prompt2prompt,instructpix2pix}. 
AR models instead predict VQ-quantized visual tokens~\cite{esser2021taming,van2017neural}, either one token at a time in a fixed order~\cite{llamagen,aim,open-magvit2,ma2025towards,ma2025stage} or as coarse-to-fine token sets~\cite{var,ma2024star,tang2024hart,han2025infinity,zhuang2025vargpt}, which are the next-token and next-set paradigms considered in this work. 
AR editing remains less explored and differs mainly in how the condition enters the generator. 
Decoding-stage methods such as ControlAR~\cite{li2024controlar}, CAR~\cite{yao2024car}, and SCALAR~\cite{xu2025scalar} inject spatial guidance during decoding at the cost of modifying the generator, whereas prefilling-based methods keep the backbone intact and prepend source-image information to the input sequence~\cite{lumina-mgpt,xin2025lumina,zhuang2025vargpt,qu2025varsr}. 
Among the latter, EditAR~\cite{mu2025editar} prepends discrete VQ tokens and SCAR~\cite{jin2025semantic} compressed visual foundation model features. 
VQ tokens may provide limited semantics~\cite{harmon,blip3,unitok}, and both inherit the bidirectional dependency structure of their encoders. 
LePA keeps the model-agnostic prefilling paradigm but constructs the prefix from causally ordered learnable queries instead of prepending encoder features.

\subsection{Query-Based Visual Conditioning}
Visual information is commonly connected to language or generative models through projections, resamplers, or learnable queries~\cite{liu2023llava,alayrac2022flamingo,li2023blip2,cha2024honeybee}. 
SEED~\cite{ge2023seed} uses a causal Q-Former and Emu~\cite{sun2024emu} a Causal Transformer to turn image features into embeddings with a causal dependency for LLM decoding, whereas Q-Former and Perceiver-style resamplers~\cite{li2023blip2,alayrac2022flamingo} let queries attend to each other bidirectionally. The causal choice is mostly taken as a premise. SEED evaluates it only on image--text retrieval, Selftok~\cite{wang2025selftok} conjectures that non-autoregressive spatial tokens limit the scaling of AR vision-language models and leaves the large-scale validation of this hypothesis to future work, and MetaQuery~\cite{pan2025transfer}, which bridges a frozen MLLM and a diffusion decoder through learnable queries, keeps causal masking for simplicity and compatibility. FlexTok~\cite{bachmann2025flextok} finds that a causal mask among the register tokens of a 1D tokenizer improves both reconstruction and downstream AR generation, though this concerns the tokens an AR model generates rather than the prefix it conditions on. 
These studies demonstrate the effectiveness of query-based interfaces, but focus on multimodal tokenization or bridging an MLLM with a separate diffusion generator. 
In contrast, LePA uses learnable queries as the conditioning prefix of an existing AR generator. Comparing causal and bidirectional queries under the same token budget, we find that the causal order improves both fidelity and consistency (Table~\ref{tab:prefix_design}), and we therefore build the prefix from causally ordered queries. 

\subsection{Looped Transformers and Adaptive Halting}
Sharing weights across depth lets a network deepen its computation without adding parameters. 
Universal Transformers~\cite{dehghani2018universal} apply a single block recurrently, ALBERT~\cite{lan2019albert} shares parameters across layers, and looped Transformers have been shown to emulate iterative algorithms~\cite{giannou2023looped,yang2024looped,fan2024looped} and to scale latent reasoning in language models~\cite{saunshi2025looptransformer,geiping2025scalingup,zhu2025scalinglatent,jeddi2026loopformer}. 
In vision, Perceiver~\cite{jaegle2021perceiver} and Slot Attention~\cite{locatello2020object} refine a small set of latents through repeated, weight-shared attention to the input, but for a fixed number of iterations. 
Adaptive computation instead lets the number of steps vary with the input. ACT~\cite{graves2016adaptive} and PonderNet~\cite{banino2021pondernet} learn a halting distribution over steps, early-exit networks stop at an intermediate layer once a prediction is confident~\cite{teerapittayanon2016branchynet,elbayad2019depth,schuster2022confident}, and Ouro~\cite{zhu2025scalinglatent} regularizes its exit distribution toward high entropy and exits once the cumulative exit probability crosses a threshold. 
LePA adopts these mechanisms. Its halting head follows the exit-distribution design of PonderNet and Ouro, and its intermediate query states are aggregated with the exit weights as in ACT. 
What differs is where the recurrence acts. LePA loops only the prefix learner, refining the causally ordered queries that condition an AR generator without looping the generator itself. 

\begin{figure*}[h]
\centering
\includegraphics[width=2.0\columnwidth]{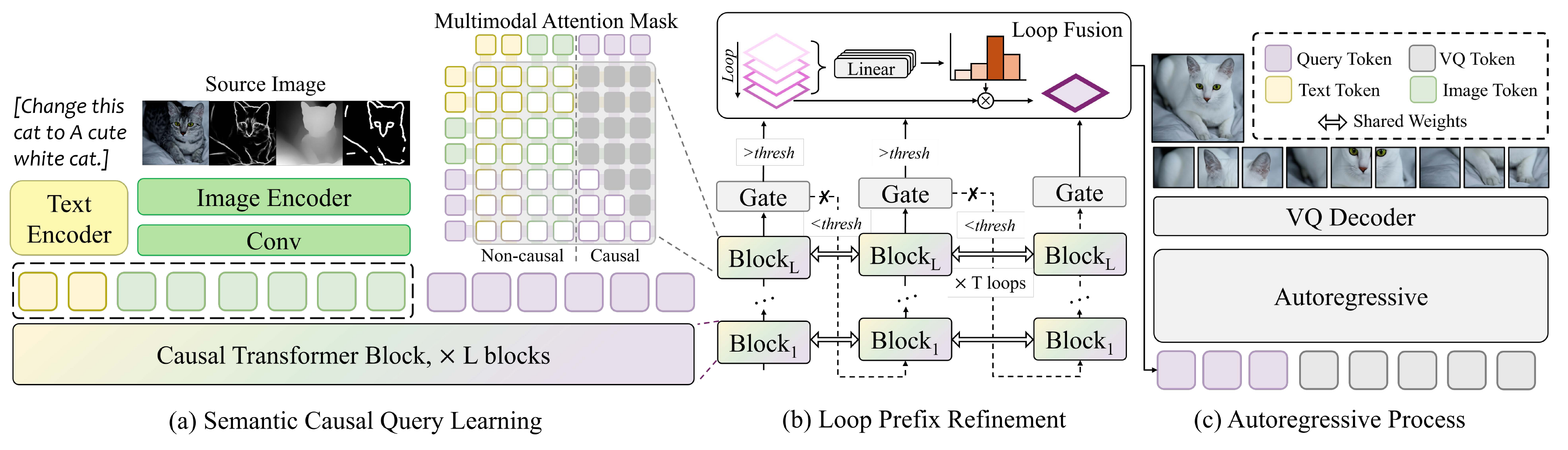}
\caption{
\textbf{Overview of our proposed LePA.} (a) Our model compresses multimodal inputs into semantic causal queries as a conditioning prefix. (b) The prefix is recurrently updated via Loop Prefix Refinement to progressively sharpen the condition. LePA can be seamlessly applied to both next-token and next-set AR paradigms.
}
\label{fig:LePA}
\end{figure*}

\section{LePA}
\label{sec:method}
In this section, we describe \textbf{LePA}, illustrated in Figure~\ref{fig:LePA}. After formulating prefilling-based conditional AR generation in Section~\ref{sec:prelim}, we present its two components. LePA first transforms source-image and instruction features into compact semantic query prefixes through \textbf{Semantic Causal Query Learning} (Section~\ref{sec:scq}), and then refines these prefixes through shared-weight recurrent updates in \textbf{Loop Prefix Refinement} (Section~\ref{sec:lpr}) before downstream autoregressive generation.

\subsection{Preliminary}
\label{sec:prelim}
An AR generator represents the target image as a sequence of discrete units $\mathbf{z}=(z_1,\dots,z_K)$ from a VQ tokenizer~\cite{esser2021taming}. 
In next-token models~\cite{llamagen}, each unit is a single token in raster order, and in next-set models~\cite{var,han2025infinity}, it is the set of tokens at one scale. 
Prefilling-based methods prepend a conditioning prefix $\mathbf{P}$ to this sequence and factorize
\begin{equation}
p_\theta(\mathbf{z}\mid\mathbf{P})=\prod_{k=1}^{K} p_\theta\big(z_k \mid z_{<k},\mathbf{P}\big).
\label{eq:prefill}
\end{equation}
The model is trained by maximizing this likelihood, which is equivalent to minimizing the cross-entropy loss
\begin{equation}
\mathcal{L}_{\mathrm{CE}} =
\mathbb{E}_{(\mathbf{z},\mathbf{P})}\Big[-\sum_{k=1}^{K}\log p_{\theta}\big(z_k \mid z_{<k}, \mathbf{P}\big)\Big].
\label{eq:ar}
\end{equation}
LePA keeps this formulation and the backbone architecture unchanged and only changes how $\mathbf{P}$ is constructed.

\subsection{Semantic Causal Query Learning}
\label{sec:scq}
Our goal is to construct a conditioning prefix that is more suitable for autoregressive image editing than direct encoder-token prefilling. 
In autoregressive editing, the conditioning prefix provides source-image context for subsequent generation and should therefore be semantically informative. 
We propose the \textbf{Semantic Causal Query Learning} module, which transforms source-image and instruction features into a compact query-based prefix under a causal order among the queries. 

We first extract source-image features using a vision foundation model $\mathcal{E}(\cdot)$, and adopt DINOv2~\cite{dinov2} in practice. 
Given a source image $\mathbf{I}_s$, the image encoder produces dense visual tokens
\begin{equation}
\mathbf{F}_s = \mathcal{E}(\mathbf{I}_s) \in \mathbb{R}^{L_s \times d},
\end{equation}
where $L_s=1024$ denotes the token length and $d$ is the feature dimension. 
Directly using $\mathbf{F}_s$ as prefilling input is not ideal, since these dense encoder tokens are not explicitly optimized for autoregressive generation and contain substantial redundancy for editing~\cite{jin2025semantic}. 
We therefore first compress the dense visual sequence into a shorter feature sequence:
\begin{equation}
\mathbf{F}_c = \mathcal{D}(\mathbf{F}_s) \in \mathbb{R}^{L_c \times d},
\end{equation}
where $\mathcal{D}(\cdot)$ denotes a learnable convolution-based downsampling module, and $L_c=256$ in our setting. We keep $\mathcal{D}(\cdot)$ lightweight, using it only to shorten the dense visual sequence while preserving the main source-image content. The subsequent causal queries then perform semantic extraction and prefix construction. 

\noindent \textbf{Query-Based Prefix Construction.}
Instead of directly prepending the compressed encoder tokens, we introduce a set of learnable query tokens $\mathbf{Q}$. 
These queries are used to extract a compact semantic representation from the source-image features. 
We set the number of query tokens to $L_q{=}256$, which balances representation capacity and efficiency, as analyzed in the supplementary material. 
Unlike the condition tokens, the queries attend to each other under a causal order, so that each query aggregates the conditions together with the queries before it. We examine the effect of this order in Table~\ref{tab:prefix_design}. 

Specifically, we feed the concatenated sequence of text instructions (or editing instructions) $\mathbf{F}_T$ (encoded by T5), compressed visual features $\mathbf{F}_c$, and query tokens $\mathbf{Q}$ (with lengths $L_T$, $L_c$, and $L_q$, respectively) into a lightweight group of causal Transformer blocks $\mathcal{T}_{\mathrm{L}}$:
\begin{equation}
\mathbf{H} = \mathcal{T}_{\mathrm{L}}([\mathbf{F}_T ; \mathbf{F}_c ; \mathbf{Q}]), \quad
\mathcal{T}_{\mathrm{L}}=\{\mathcal{B}_n\}_{n=1}^{N},
\end{equation}
where $\mathcal{B}_n$ denotes the $n$-th causal Transformer block, and $N=3$ by default. 

Following the register mask of FlexTok~\cite{bachmann2025flextok} and the causal Q-Former of SEED~\cite{ge2023seed}, we apply different attention patterns to different segments of the sequence, as illustrated in Figure~\ref{fig:LePA}(a). The text tokens $\mathbf{F}_T$ and the compressed visual features $\mathbf{F}_c$ are treated as non-causal condition tokens, while the learnable queries $\mathbf{Q}$ are updated causally. 
Accordingly, the overall attention pattern can be formulated by the following hybrid attention mask:
\begin{equation}
\mathbf{M}=
\begin{bmatrix}
\mathbf{1}_{(L_T+L_c)\times (L_T+L_c)} & \mathbf{0}_{(L_T+L_c)\times L_q} \\
\mathbf{1}_{L_q\times (L_T+L_c)} & \mathbf{A}_{q}
\end{bmatrix},
\end{equation}
where $\mathbf{M}_{ij}=1$ allows the $i$-th token to attend to the $j$-th token, and $\mathbf{A}_{q}\in\mathbb{R}^{L_q\times L_q}$ is the causal mask among the queries, defined as 
\begin{equation}
(\mathbf{A}_{q})_{ij}=
\begin{cases}
1, & j \le i,\\
0, & j > i.
\end{cases}
\end{equation}

We then take the output hidden states corresponding to the query tokens as
\begin{equation}
    \mathbf{H}_Q = \mathbf{H}[L_T + L_c : L_T + L_c + L_q],
\end{equation}
which serve as the semantic causal prefix for subsequent autoregressive generation. 

\subsection{Loop Prefix Refinement}
\label{sec:lpr}

Although the Semantic Causal Query Learning module provides a compact conditioning prefix, the prefix can be further refined after it is built, and repeated passes through the same blocks improve it over a single pass (Table~\ref{tab:layer_loop_ablation}). Since different inputs may benefit from different numbers of passes, we also let the number of passes adapt to the input. To this end, we propose \textbf{Loop Prefix Refinement}, as illustrated in Figure~\ref{fig:LePA}(b), which recurrently updates the query prefix through multiple passes of shared Transformer blocks~\cite{dehghani2018universal,saunshi2025looptransformer}. 

Given the text tokens $\mathbf{F}_T$, compressed visual features $\mathbf{F}_c$, and learnable queries $\mathbf{Q}$, we initialize the refinement loop with
\begin{equation}
\mathbf{H}^{(0)}=[\mathbf{F}_T;\mathbf{F}_c;\mathbf{Q}],
\end{equation}
and recurrently update the sequence for at most $T$ steps:
\begin{equation}
\begin{aligned}
\mathbf{H}^{(t)}
&= \mathcal{T}_{\mathrm{L}}\!\left(\mathbf{H}^{(t-1)}\right), \\
\mathbf{Q}^{(t)}
&= \operatorname{Select}_{Q}\!\left(\mathbf{H}^{(t)}\right),
\qquad t=1,\dots,T .
\end{aligned}
\end{equation}
Here, the first pass realizes Semantic Causal Query Learning, while the subsequent $T-1$ passes iteratively refine its output; thus, $T$ denotes the total number of passes, which we set to $T{=}4$ by default. $\operatorname{Select}_{Q}(\cdot)$ extracts the hidden states at the query-token positions, and the weights of $\mathcal{T}_{\mathrm{L}}$ are shared across all passes. 

To adaptively combine intermediate refinement states, a lightweight halting head predicts an exit probability $\lambda_t\in(0,1)$ from the pooled query feature at each step, following the adaptive computation paradigm~\cite{graves2016adaptive,banino2021pondernet,zhu2025scalinglatent}. As in Ouro~\cite{zhu2025scalinglatent}, the exit weight $w^{(t)}$ is the probability of exiting at step $t$ for the first time, and the last step takes the remaining probability mass:
\begin{equation}
w^{(t)}=\lambda_t\prod_{j<t}\big(1-\lambda_j\big),\ \ t<T,
\qquad
w^{(T)}=\prod_{j<T}\big(1-\lambda_j\big).
\end{equation}
The final refined prefix aggregates the intermediate query states with these weights, which sum to one by construction:
\begin{equation}
\mathbf{Q}_{r}=\sum_{t=1}^{T} w^{(t)}\mathbf{Q}^{(t)}.
\end{equation}
In this way, the model can adaptively leverage refinement states from different steps rather than relying on a fixed refinement depth. 

During training, the exit weights may collapse prematurely to a single step, which weakens multi-step refinement. To alleviate this, following Ouro~\cite{zhu2025scalinglatent}, we impose an entropy regularization on the exit distribution:
\begin{equation}
H_b=-\sum_{t=1}^{T} w_b^{(t)} \log \big(w_b^{(t)}+\epsilon\big),
\end{equation}
and define the corresponding regularization term as
\begin{equation}
\mathcal{L}_{\mathrm{ent}}
=
-\beta \, \alpha(s)\,
\frac{1}{B}\sum_{b=1}^{B} H_b,
\end{equation}
where $\beta$ is the regularization weight, $\epsilon$ is a small constant for numerical stability, $B$ is the mini-batch size, and $\alpha(s)$ is a cosine annealing coefficient with normalized training progress $s\in[0,1]$. Minimizing $\mathcal{L}_{\mathrm{ent}}$ therefore maximizes the exit-distribution entropy during the early stage, discouraging premature concentration on a single refinement step. 
The refined prefix $\mathbf{Q}_{r}$ serves as the prefix $\mathbf{P}$ in Eq.~\eqref{eq:prefill}, and the prefix learner is trained jointly with the backbone using $\mathcal{L}_{\mathrm{CE}}$ in Eq.~\eqref{eq:ar}. The final training objective is
\begin{equation}
\mathcal{L}=\mathcal{L}_{\mathrm{CE}}+\mathcal{L}_{\mathrm{ent}}.
\end{equation}

\begin{table*}[t]
\centering
\caption{\textbf{C2I controllable generation on ImageNet-256~\cite{deng2009imagenet}}. NTP and NSP denote the next-token and next-set prediction paradigms. For each method we report its largest available backbone. \textbf{Bold} and \underline{underlined} values mark the best and second-best results within each paradigm. Rows shaded in \colorbox[rgb]{0.91,0.95,0.95}{\phantom{xx}} are our methods.}
\label{tab:c2i_result}
\setlength{\tabcolsep}{1.8mm}
\small
\begin{tabular}{c|c|c|cc|cc|cc|cc|cc}
\toprule
\multirow{2}{*}{Type} & \multirow{2}{*}{Method} & \multirow{2}{*}{Model} 
& \multicolumn{2}{c|}{Canny}
& \multicolumn{2}{c|}{Depth}
& \multicolumn{2}{c|}{Normal}
& \multicolumn{2}{c|}{HED}
& \multicolumn{2}{c}{Sketch} \\
& & & FID$\downarrow$ & F1$\uparrow$ & FID$\downarrow$ & RMSE$\downarrow$ & FID$\downarrow$ & RMSE$\downarrow$ & FID$\downarrow$ & SSIM$\uparrow$ & FID$\downarrow$ & F1$\uparrow$ \\
\midrule
\multirow{5}{*}{NTP} &
ControlAR~\cite{li2024controlar} & LlamaGen-L
& 7.69 & \textbf{34.91} & 4.19 & \textbf{31.11}
& - & - & - & - & - & - \\
& SCAR-Uni~\cite{jin2025semantic} & LlamaGen-L
& \underline{2.54} & 31.27
& \underline{2.77} & 34.35
& 2.51 & 27.73
& {2.39} & 77.08
& \textbf{3.02} & 77.51 \\
& SCAR~\cite{jin2025semantic} & LlamaGen-L
& {2.69} & 31.82 & \textbf{2.69} & 32.82
& \underline{2.50} & \underline{26.05} & 2.67 & \underline{79.29} & \underline{3.04} & \underline{78.30} \\
& \cellcolor[rgb]{0.91,0.95,0.95}LePA-Uni (Ours) & \cellcolor[rgb]{0.91,0.95,0.95}LlamaGen-L
& \cellcolor[rgb]{0.91,0.95,0.95}\textbf{2.31} & \cellcolor[rgb]{0.91,0.95,0.95}33.57
& \cellcolor[rgb]{0.91,0.95,0.95}3.40 & \cellcolor[rgb]{0.91,0.95,0.95}33.38
& \cellcolor[rgb]{0.91,0.95,0.95}2.81 & \cellcolor[rgb]{0.91,0.95,0.95}26.48
& \cellcolor[rgb]{0.91,0.95,0.95}\textbf{2.04} & \cellcolor[rgb]{0.91,0.95,0.95}78.52
& \cellcolor[rgb]{0.91,0.95,0.95}3.81 & \cellcolor[rgb]{0.91,0.95,0.95}77.88 \\
& \cellcolor[rgb]{0.91,0.95,0.95}LePA (Ours) & \cellcolor[rgb]{0.91,0.95,0.95}LlamaGen-L
& \cellcolor[rgb]{0.91,0.95,0.95}2.84 & \cellcolor[rgb]{0.91,0.95,0.95}\underline{33.58} & \cellcolor[rgb]{0.91,0.95,0.95}3.06 & \cellcolor[rgb]{0.91,0.95,0.95}\underline{31.83}
& \cellcolor[rgb]{0.91,0.95,0.95}\textbf{2.33} & \cellcolor[rgb]{0.91,0.95,0.95}\textbf{24.85} & \cellcolor[rgb]{0.91,0.95,0.95}\underline{2.15} & \cellcolor[rgb]{0.91,0.95,0.95}\textbf{80.59} & \cellcolor[rgb]{0.91,0.95,0.95}3.45 & \cellcolor[rgb]{0.91,0.95,0.95}\textbf{78.89} \\
\midrule
\multirow{8}{*}{NSP} &
CAR~\cite{yao2024car} & VAR-d30
& 8.30 & - & 6.90 & - & 6.60 & - & 5.60 & - & 10.20 & - \\
& ControlVAR~\cite{controlvar} & VAR-d30
& 7.85 & - & 6.50 & - & 6.20 & - & - & - & - & - \\
& SCAR-Uni~\cite{jin2025semantic} & VAR-d20
& 2.22 & 29.61
& 3.27 & 35.08
& 3.16 & 27.73
& 1.98 & 75.67
& \underline{3.37} & 77.06 \\
& SCAR~\cite{jin2025semantic} & VAR-d20
& \underline{1.97} & 31.27 
& 3.29 & 33.32 
& 2.96 & 26.73 
& \underline{1.51} & 79.72 
& 3.39 & 77.74 \\
& SCALAR-Uni~\cite{xu2025scalar} & VAR-d20
& 2.64 & 31.68
& 3.69 & 37.12
& 3.56 & 29.48
& 2.37 & 72.82
& 4.05 & 75.76 \\
& SCALAR~\cite{xu2025scalar} & VAR-d24
& 2.14 & 33.14 
& \underline{3.09} & 33.13 
& 3.09 & 27.45 
& 1.72 & 76.98 
& 3.57 & 77.58 \\
& \cellcolor[rgb]{0.91,0.95,0.95}LePA-Uni (Ours) & \cellcolor[rgb]{0.91,0.95,0.95}VAR-d20
& \cellcolor[rgb]{0.91,0.95,0.95}2.19 & \cellcolor[rgb]{0.91,0.95,0.95}\underline{34.38}
& \cellcolor[rgb]{0.91,0.95,0.95}3.18 & \cellcolor[rgb]{0.91,0.95,0.95}\underline{32.04}
& \cellcolor[rgb]{0.91,0.95,0.95}\underline{2.85} & \cellcolor[rgb]{0.91,0.95,0.95}\underline{25.33}
& \cellcolor[rgb]{0.91,0.95,0.95}1.70 & \cellcolor[rgb]{0.91,0.95,0.95}\underline{80.74}
& \cellcolor[rgb]{0.91,0.95,0.95}3.64 & \cellcolor[rgb]{0.91,0.95,0.95}\underline{78.14} \\
& \cellcolor[rgb]{0.91,0.95,0.95}LePA (Ours) & \cellcolor[rgb]{0.91,0.95,0.95}VAR-d20
& \cellcolor[rgb]{0.91,0.95,0.95}\textbf{1.89} & \cellcolor[rgb]{0.91,0.95,0.95}\textbf{34.58} 
& \cellcolor[rgb]{0.91,0.95,0.95}\textbf{2.27} & \cellcolor[rgb]{0.91,0.95,0.95}\textbf{31.75}
& \cellcolor[rgb]{0.91,0.95,0.95}\textbf{1.98} & \cellcolor[rgb]{0.91,0.95,0.95}\textbf{24.36} 
& \cellcolor[rgb]{0.91,0.95,0.95}\textbf{1.40} & \cellcolor[rgb]{0.91,0.95,0.95}\textbf{81.96} 
& \cellcolor[rgb]{0.91,0.95,0.95}\textbf{2.93} & \cellcolor[rgb]{0.91,0.95,0.95}\textbf{78.88} \\
\bottomrule
\end{tabular}
\end{table*}

\begin{figure*}[!t]
\centering
\includegraphics[width=1.8\columnwidth]{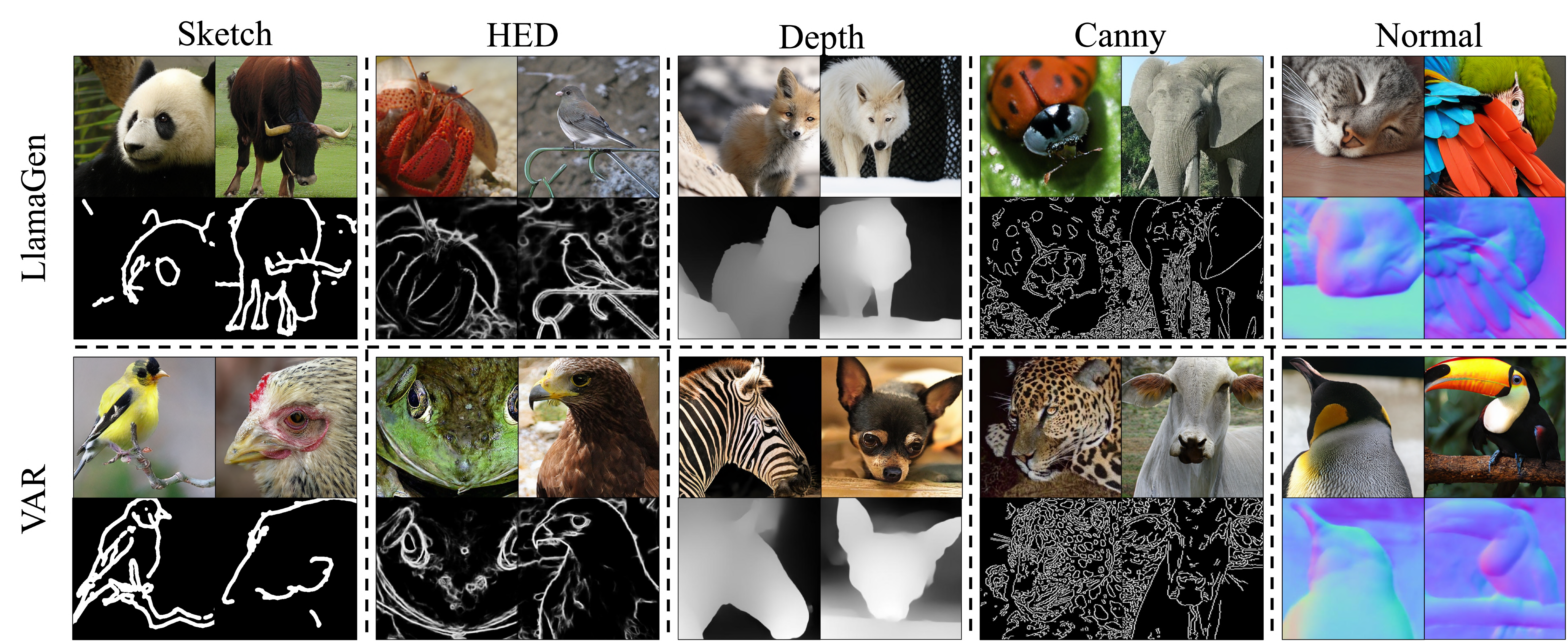}
\caption{
\textbf{Visualization of C2I controllable generation results using LePA on top of VAR~\cite{var} and LlamaGen~\cite{llamagen} backbones.}
}
\label{fig:c2i}
\end{figure*}

This regularization stabilizes adaptive refinement training by encouraging more balanced use of different refinement steps in the early stage of training. During inference, the loop stops at the first step $t^\ast$ whose cumulative exit weight exceeds a threshold $\tau$ (0.8 by default), and the prefix aggregates $\{\mathbf{Q}^{(t)}\}_{t\le t^\ast}$ with renormalized exit weights, so that the number of passes adapts to each input.

\section{Experiments}

\begin{table*}[!t]
\centering
\caption{\textbf{Quantitative results of T2I controllable generation on MultiGen-20M~\cite{unicontrol}}. \textbf{Bold} and \underline{underlined} values mark the best and second-best results. The row shaded in \colorbox[rgb]{0.91,0.95,0.95}{\phantom{xx}} is our method.}
\label{tab:t2i_result}
\setlength{\tabcolsep}{2mm}
\small
\begin{tabular}{c|c|cc|cc|cc|cc}
\toprule
\multirow{2}{*}{Method}  & \multirow{2}{*}{Model} 
& \multicolumn{2}{c|}{Depth} 
& \multicolumn{2}{c|}{HED} 
& \multicolumn{2}{c|}{Canny} 
& \multicolumn{2}{c}{Lineart} \\
& & FID$\downarrow$ & RMSE$\downarrow$ & FID$\downarrow$ & SSIM$\uparrow$ & FID$\downarrow$ & F1-Score$\uparrow$ & FID$\downarrow$ & SSIM$\uparrow$ \\
\midrule
ControlNet~\cite{controlnet} & SD1.5
& 17.76 & 35.90
& 15.41 & 76.21
& 14.73 & 34.65
& 17.44 & 70.54 \\
T2I-Adapter~\cite{t2i-adapter} & SD1.5
& 22.52 & 48.40
& - & -
& 15.96 & 23.65
& - & - \\
ControlNet++~\cite{controlnet++} & SD1.5
& 16.66 & 28.32
& 15.01 & 80.97
& 18.23 & 37.04
& 13.88 & \underline{83.99} \\ 
UniControl~\cite{unicontrol} & SD1.5
& 18.66 & 39.18
& 15.99 & 79.69
& 19.94 & 30.82
& - & - \\ 
OmniGen~\cite{omnigen} & Phi-3
& - & 31.71
& - & 83.32
& - & \textbf{38.96}
& - & - \\
Ctrl-U~\cite{zhang2024ctrl} & SD1.5
& 15.48 & \textbf{25.86}
& 11.59 & 84.01
& - & -
& 11.99 & \textbf{84.88} \\
\midrule
ControlAR~\cite{li2024controlar} & LlamaGen-XL
& 14.61 & 29.01 
& 10.53 & \textbf{85.63}
& 17.51 & \underline{37.08}
& 12.41 & 79.22 \\
EditAR~\cite{mu2025editar} & LlamaGen-XL
& 15.97 & 34.93 
& - & - 
& 13.91 & - 
& - & - \\
SCAR~\cite{jin2025semantic} & LlamaGen-XL
& \underline{13.77} & 28.89 
& \underline{8.41} & 83.09 
& \textbf{10.82} & 32.46 
& \underline{8.91} & 73.52 \\
\cellcolor[rgb]{0.91,0.95,0.95}LePA (Ours) & \cellcolor[rgb]{0.91,0.95,0.95}LlamaGen-XL
& \cellcolor[rgb]{0.91,0.95,0.95}\textbf{13.64} & \cellcolor[rgb]{0.91,0.95,0.95}\underline{27.65}
& \cellcolor[rgb]{0.91,0.95,0.95}\textbf{7.66} & \cellcolor[rgb]{0.91,0.95,0.95}\underline{84.33}
& \cellcolor[rgb]{0.91,0.95,0.95}\underline{11.71} & \cellcolor[rgb]{0.91,0.95,0.95}33.27
& \cellcolor[rgb]{0.91,0.95,0.95}\textbf{8.04} & \cellcolor[rgb]{0.91,0.95,0.95}79.62 \\
\bottomrule
\end{tabular}
\end{table*}

\subsection{Experimental Setup}
\noindent \textbf{Datasets.}
We conduct experiments on three core tasks: 
(1) For C2I controllable generation, we rely on ImageNet-256~\cite{deng2009imagenet} for both training and evaluation, where five types of structural control signals are considered, namely Canny, Depth, Normal, HED, and Sketch. 
(2) For T2I controllable generation, models are trained and evaluated on MultiGen-20M~\cite{unicontrol}, following prior works to incorporate control conditions such as Depth, Canny, HED, and Lineart. 
(3) For instruction-driven image editing, we utilize SEED-Edit-Unsplash~\cite{ge2024seed} for training and benchmark performance on PIE-Bench~\cite{ju2023direct}. 

\noindent \textbf{Training Details.} 
Following prior work~\cite{li2024controlar,jin2025semantic,xu2025scalar,mu2025editar}, we use LlamaGen~\cite{llamagen} and VAR~\cite{var} as backbones and fully fine-tune them together with the prefix learner. 
All models are trained on 8 NVIDIA H20 GPUs using DINOv2-S~\cite{dinov2} as the default visual encoder. 
For C2I generation ($256{\times}256$), we explore both next-set (VAR~\cite{var}, 10 epochs) and next-token (LlamaGen~\cite{llamagen}, 20 epochs) settings, and additionally train LePA-Uni with uniformly sampled control conditions for flexible multi-condition inference. 
For T2I and editing tasks ($512{\times}512$), we adopt LlamaGen-XL with a T5 text encoder~\cite{t5}, trained for 5 and 2 epochs, respectively. 

\noindent \textbf{Evaluation Metrics.}
We evaluate overall generation quality using Fréchet Inception Distance (FID)~\cite{heusel2017gans}. To measure conditional consistency, we employ modality-specific metrics comparing input control maps with those extracted from generated outputs: F1-Score for fine edges (Canny, Sketch), RMSE for dense geometry (Depth, Normal), and SSIM for thick boundaries (HED, Lineart). Performance is reported on the 50K ImageNet-256 validation set for C2I, and the 5K MultiGen-20M validation subset for T2I. For instruction-driven editing, we assess structure and background preservation via Structure Distance, LPIPS, MSE, PSNR, and SSIM, while adopting CLIP similarity to gauge instruction-image alignment.


\begin{figure*}[!t]
\centering
\includegraphics[width=2.0\columnwidth]{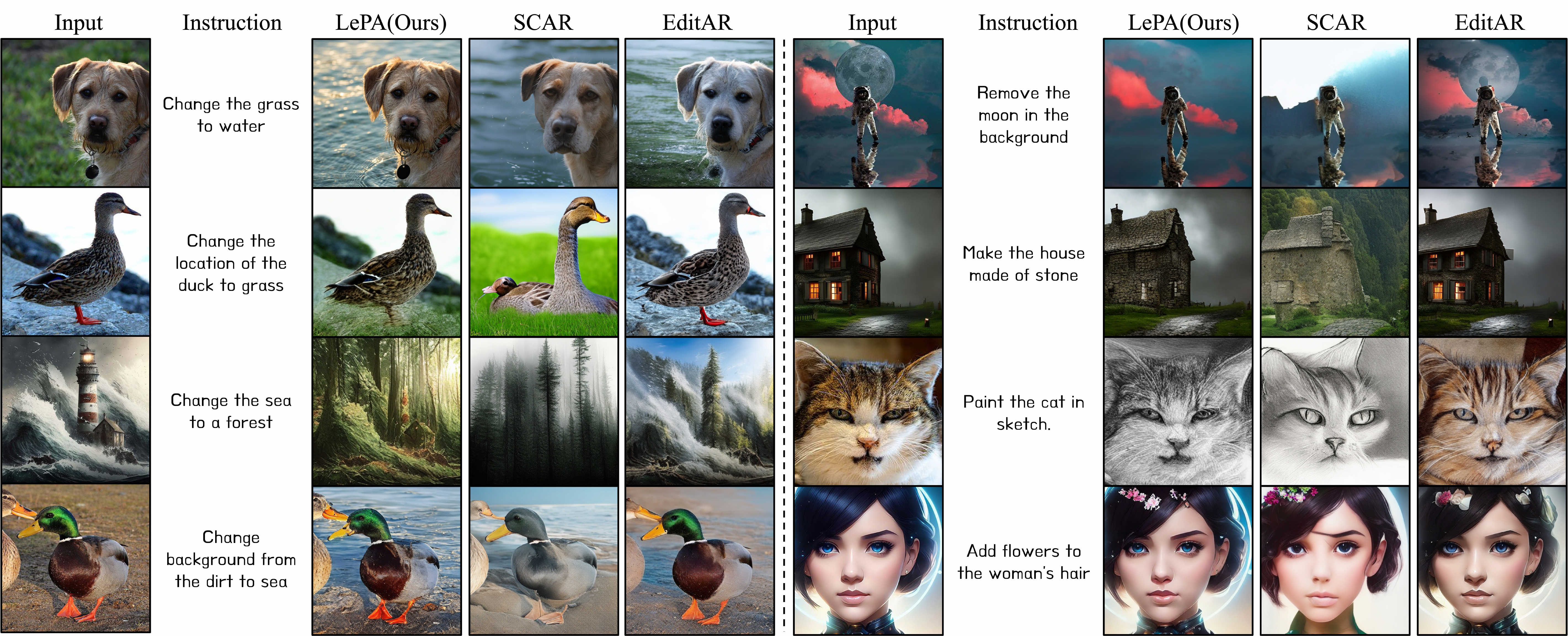}
\caption{
\textbf{Qualitative comparisons of instruction-based image editing.} Our method better follows editing instructions while preserving the unedited regions of the source image.
}
\label{fig:edit}
\end{figure*}

\begin{figure}[!t]
\centering
\includegraphics[width=1.0\columnwidth]{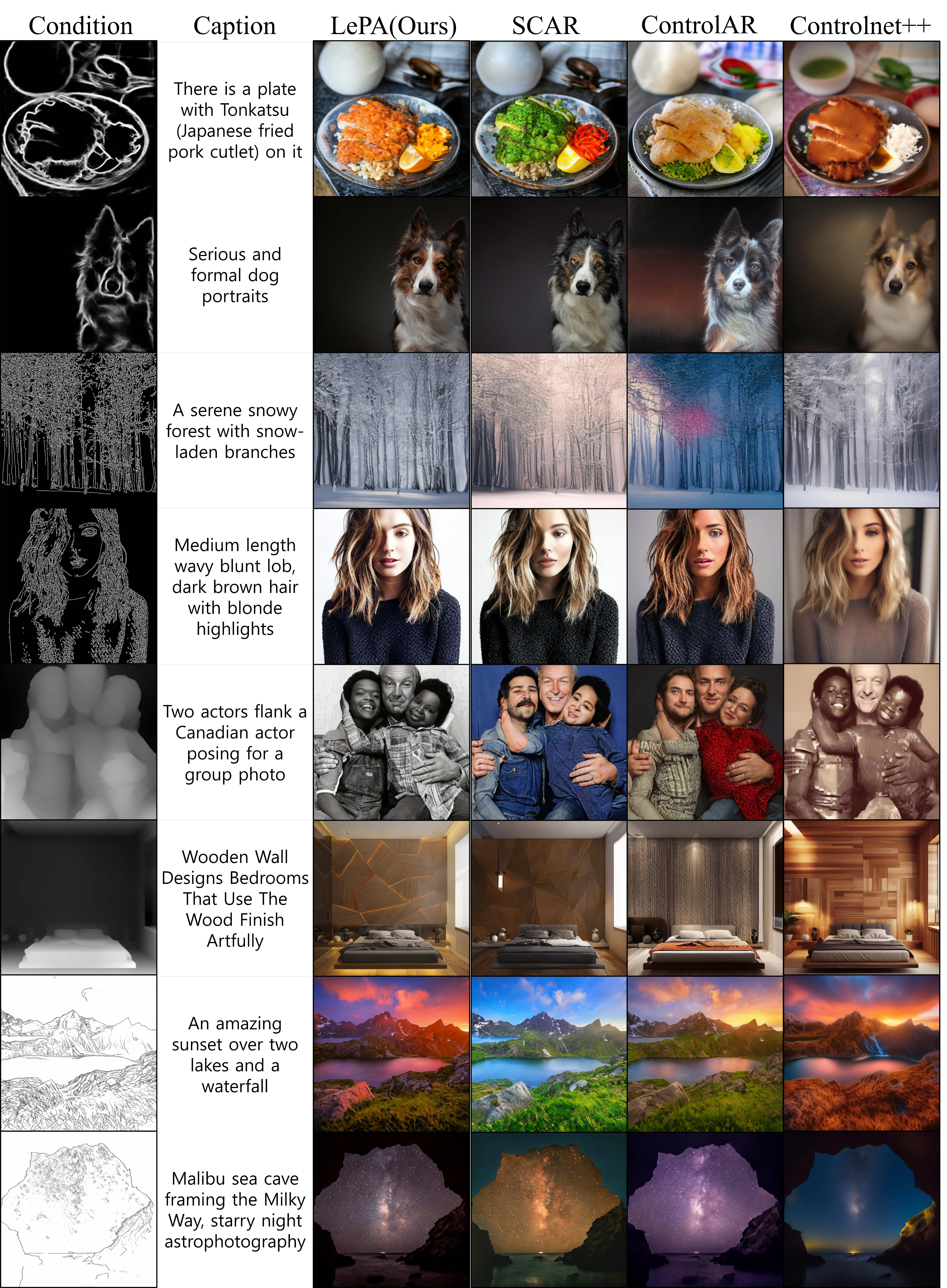}
\caption{
\textbf{Visualization of T2I controllable generation across four conditions on MultiGen-20M~\cite{unicontrol}.}
}
\label{fig:t2i}
\end{figure}

\subsection{Controllable Generation Results}

\noindent \textbf{C2I Controllable Generation.}
Table~\ref{tab:c2i_result} reports quantitative results on ImageNet-256 across five conditions under both next-token and next-set paradigms, with results for all backbone scales in the supplementary material. Qualitative examples are shown in Figure~\ref{fig:c2i}. 
Under the next-token setting, LePA with LlamaGen-L improves all five condition-consistency metrics over SCAR with the same backbone; for example, Canny F1-Score increases from 31.82 to \textbf{33.58}, while Depth and Normal RMSE decrease from 32.82 to \textbf{31.83} and from 26.05 to \textbf{24.85}, respectively. It also improves FID on Normal and HED, and attains a far lower FID than the decoding-stage ControlAR (2.84 vs.\ 7.69 on Canny). 
Under next-set prediction, LePA with VAR-d20 achieves the best FID and condition-consistency score for all five control types among the listed methods, including those built on the larger VAR-d30. For example, compared with SCAR using the same backbone, Canny FID/F1-Score improves from 1.97/31.27 to \textbf{1.89/34.58}, and HED FID/SSIM improves from 1.51/79.72 to \textbf{1.40/81.96}. These results support the generality of the learned prefix across next-token and next-set AR paradigms. 
Beyond per-condition models, the unified variant LePA-Uni is trained once with uniformly sampled conditions. Against the unified baselines SCAR-Uni and SCALAR-Uni, it improves all five condition-consistency metrics under both paradigms and attains the best next-token Canny FID (\textbf{2.31}), showing that a single learned-prefix model can serve diverse control types without per-condition training.

\noindent \textbf{T2I Controllable Generation.}
As shown in Table~\ref{tab:t2i_result}, LePA improves all four condition-consistency metrics over SCAR under the same LlamaGen-XL backbone. Depth RMSE decreases from 28.89 to 27.65, HED SSIM increases from 83.09 to 84.33, Canny F1-Score increases from 32.46 to 33.27, and Lineart SSIM increases from 73.52 to 79.62. LePA also improves FID on Depth, HED, and Lineart. Among the listed diffusion-based methods, it achieves the lowest FID on all four control types. Together, these results show that the learned prefix consistently strengthens condition adherence while maintaining strong generation quality. 
Figure~\ref{fig:t2i} qualitatively illustrates the improved structural adherence of LePA under the four control types.

\subsection{Instruction Editing Results}

\noindent \textbf{Quantitative Results.}
Table~\ref{tab:image-editing} presents results on PIE-Bench, evaluating structure preservation, background reconstruction, and instruction-image alignment.
Under the same LlamaGen-XL backbone, LePA consistently improves over the AR prefilling baseline SCAR~\cite{jin2025semantic}. Compared with SCAR, LePA reduces Structure Distance by \textbf{40.9\%} (18.30 vs.\ 30.98), LPIPS by \textbf{19.0\%} (85.14 vs.\ 105.09), and MSE by \textbf{24.9\%} (62.63 vs.\ 83.47), while improving PSNR by \textbf{1.33 dB} and SSIM by 1.57 points.
LePA also achieves an edited-region CLIP similarity of \textbf{23.39}, indicating stronger instruction adherence while preserving the unedited background.
These results show that learned query prefixes provide a more effective conditioning interface for AR editing than directly projected encoder features.

\noindent \textbf{Qualitative Results.}
As shown in Figure~\ref{fig:edit}, compared with EditAR~\cite{mu2025editar} and SCAR~\cite{jin2025semantic}, LePA follows editing instructions more faithfully while producing sharper boundaries and more accurate texture transfer. The examples also exhibit fewer over-editing artifacts, consistent with the quantitative gains in edited-region CLIP similarity and background preservation.

\subsection{Ablation Study}
We conduct ablation studies on MultiGen-20M using LlamaGen-XL to validate the key design choices in LePA. 

\begin{table*}[!t]
\centering 
\caption{
\textbf{Quantitative comparison of our LePA with existing methods on PIE-Bench~\cite{ju2023direct}}. ControlAR* is a retrained variant of ControlAR adapted for editing. \textbf{Bold} and \underline{underlined} values mark the best and second-best results. The row shaded in \colorbox[rgb]{0.91,0.95,0.95}{\phantom{xx}} is our method.
}
\label{tab:image-editing}
\setlength{\tabcolsep}{2mm}
\small
\begin{tabular}{c|c|ccccccc}
\toprule
 \multirow{2}{*}{Method} & \multirow{2}{*}{Model} & Structure & \multicolumn{4}{c}{Background Preservation} & \multicolumn{2}{c}{CLIP Similarity} \\
\cmidrule(lr){3-3} \cmidrule(lr){4-7} \cmidrule(lr){8-9}
& & Distance$\downarrow$  & PSNR$\uparrow$    & LPIPS$\downarrow$      & MSE$\downarrow$     & SSIM$\uparrow$   & Whole$\uparrow$        & Edited$\uparrow$           \\
\midrule
InstructDiffusion~\cite{geng2024instructdiffusion} & SD1.5
& 74.21 & 20.88 & 142.35 & 353.45 & 76.70 & 24.06 & 21.57 \\
MGIE~\cite{fu2023guiding}  & SD1.5
& 67.41 & 21.20 & 142.25 & 295.11 & \underline{77.52} & 24.28 & 21.79 \\
SEED-X-Edit~\cite{ge2024seed}  & SDXL
& 61.69 & 18.80 & 173.63 & 209.05 & 75.13 & \textbf{25.51} & 21.87 \\
InstructPix2Pix~\cite{instructpix2pix}  & SD1.5
& 107.43 & 16.69 & 271.33 & 392.22 & 68.39 & 23.49 & \underline{22.20} \\
\midrule
ControlAR*~\cite{li2024controlar}  & LlamaGen-XL
& 116.99 & 14.63 & 289.34 & 590.63 & 63.03 & 23.12 & 21.43  \\ 
EditAR~\cite{mu2025editar} & LlamaGen-XL
& 39.43 & 21.32 & 117.15 & 130.27 & 75.13 & 24.87 & 21.87 \\
SCAR~\cite{jin2025semantic} & LlamaGen-XL
& \underline{30.98} & \underline{22.59} & \underline{105.09} & \underline{83.47} & 76.73 & 25.08 & 21.88  \\ 
\cellcolor[rgb]{0.91,0.95,0.95}LePA (Ours) & \cellcolor[rgb]{0.91,0.95,0.95}LlamaGen-XL
& \cellcolor[rgb]{0.91,0.95,0.95}\textbf{18.30} & \cellcolor[rgb]{0.91,0.95,0.95}\textbf{23.92} 
& \cellcolor[rgb]{0.91,0.95,0.95}\textbf{85.14} & \cellcolor[rgb]{0.91,0.95,0.95}\textbf{62.63} 
& \cellcolor[rgb]{0.91,0.95,0.95}\textbf{78.30} & \cellcolor[rgb]{0.91,0.95,0.95}\underline{25.28} 
& \cellcolor[rgb]{0.91,0.95,0.95}\textbf{23.39} \\
\bottomrule
\end{tabular}
\end{table*}

\begin{table}[!t]
\centering
\caption{\textbf{Ablation on the conditioning prefix design on MultiGen-20M~\cite{unicontrol} under the same 256-token budget.}}
\label{tab:prefix_design}
\resizebox{1.0\columnwidth}{!}{
\setlength{\tabcolsep}{1mm}
\begin{tabular}{c|cc|cc}
\toprule
\multirow{2}{*}{Conditioning Prefix}
& \multicolumn{2}{c|}{HED} & \multicolumn{2}{c}{Depth} \\
& FID$\downarrow$ & SSIM$\uparrow$ & FID$\downarrow$ & RMSE$\downarrow$ \\
\midrule
Encoder Prefix (DINOv2-S + MLP) & 10.51 & 80.62 & 15.26 & 29.91 \\
Bidirectional Query Prefix ($T{=}1$) & 9.71 & 78.52 & 15.03 & 33.87 \\
Causal Query Prefix ($T{=}1$) & 8.97 & \underline{82.70} & 14.64 & \underline{28.83} \\
Bidirectional Query Prefix ($T{=}4$) & \underline{8.83} & 80.64 & \underline{14.01} & 29.78 \\
\rowcolor[rgb]{0.91,0.95,0.95}
Causal Query Prefix (LePA, $T{=}4$) & \textbf{7.66} & \textbf{84.33} & \textbf{13.64} & \textbf{27.65} \\
\bottomrule
\end{tabular}
}
\end{table}

\begin{table}[!t]
\centering 
\caption{\textbf{Ablation on the number of Transformer layers $N$ and loop refinement steps $T$.} Params denotes the percentage of additional parameters relative to the AR backbone, and effective depth is $N{\times}T$.}
\label{tab:layer_loop_ablation}
\resizebox{1.0\columnwidth}{!}{
\small 
\setlength{\tabcolsep}{1mm} 
\renewcommand{\arraystretch}{1.0} 
\begin{tabular}{c|c|cc|c|c|cc} 
\toprule 
\multirow{2}{*}{Group} & \multirow{2}{*}{Index} & \multirow{2} {*}{\shortstack{Layers \\$N$}} & \multirow{2}{*} {\shortstack{Steps \\$T$}} & \multirow{2}{*} {\shortstack{Params \\ (\%)}} & \multirow{2}{*} {\shortstack{Eff.\\Depth}}
& \multicolumn{2}{c}{HED} \\
 & & & & & & FID$\downarrow$ & SSIM$\uparrow$    \\ 
\midrule 
\multirow{4}{*}{\shortstack{Fix $N$\\vary $T$}} 
& (a) & 3 & 1 & 11.7 & 3  & 8.97 & 82.70  \\ 
& (b) & 3 & 2 & 11.7 & 6  & 8.23 & \underline{83.76}  \\ 
& \cellcolor[rgb]{0.91,0.95,0.95}(c) & \cellcolor[rgb]{0.91,0.95,0.95}3 & \cellcolor[rgb]{0.91,0.95,0.95}4 & \cellcolor[rgb]{0.91,0.95,0.95}11.7 & \cellcolor[rgb]{0.91,0.95,0.95}12 & \cellcolor[rgb]{0.91,0.95,0.95}\textbf{7.66} & \cellcolor[rgb]{0.91,0.95,0.95}\textbf{84.33}  \\
& (d) & 3 & 8 & 11.7 & 24 & \underline{7.84} & 83.03  \\
\midrule
\multirow{4}{*}{\shortstack{Fix\\$N{\times}T$\\$=12$}}
& (e) & 1  & 12 & 7.1 & 12 & 9.44 & 82.15  \\
& (f) & 2  & 6 & 9.4 & 12 & 8.09 & 83.91  \\
& \cellcolor[rgb]{0.91,0.95,0.95}(g) & \cellcolor[rgb]{0.91,0.95,0.95}3  & \cellcolor[rgb]{0.91,0.95,0.95}4 & \cellcolor[rgb]{0.91,0.95,0.95}11.7 & \cellcolor[rgb]{0.91,0.95,0.95}12 & \cellcolor[rgb]{0.91,0.95,0.95}\underline{7.66} & \cellcolor[rgb]{0.91,0.95,0.95}\textbf{84.33} \\
& (h) & 12  & 1 & 32.5 & 12 & \textbf{7.64} & \underline{84.28} \\
\bottomrule
\end{tabular}
}
\end{table}

\begin{table}[!t]
\centering
\caption{\textbf{Efficiency comparison under the same setting on one NVIDIA L40S.} Training speed is normalized to EditAR~\cite{mu2025editar}.}
\label{tab:efficiency}
\resizebox{1.0\columnwidth}{!}{
\small
\setlength{\tabcolsep}{1mm}
\renewcommand{\arraystretch}{1.0}
\begin{tabular}{c|c|cc|cc}
\toprule
\multirow{2}{*}{Method} & \multirow{2}{*}{\makecell{Prefix\\Tokens}}
& \multicolumn{2}{c|}{Training}
& \multicolumn{2}{c}{Inference} \\
& & Speed$\uparrow$ & Memory$\downarrow$ & Latency$\downarrow$ & Memory$\downarrow$ \\
\midrule
EditAR & 1024 & 1.00$\times$ & 36.5 GB & \textbf{23.8 s} & 5.2 GB \\
SCAR & 256 & \textbf{1.82$\times$} & \underline{22.4 GB} & \underline{24.1 s} & \underline{4.5 GB} \\
\cellcolor[rgb]{0.91,0.95,0.95}LePA & \cellcolor[rgb]{0.91,0.95,0.95}256 & \cellcolor[rgb]{0.91,0.95,0.95}\underline{1.76$\times$} & \cellcolor[rgb]{0.91,0.95,0.95}\textbf{21.9 GB} & \cellcolor[rgb]{0.91,0.95,0.95}\textbf{23.8 s} & \cellcolor[rgb]{0.91,0.95,0.95}\textbf{4.3 GB} \\
\bottomrule
\end{tabular}
}

\end{table}

\noindent \textbf{Conditioning Prefix Design.}
Table~\ref{tab:prefix_design} compares conditioning prefixes under the same 256-token budget on HED and Depth. With $T{=}1$, bidirectional queries improve FID over the encoder prefix but reduce conditional consistency on both controls, whereas causal queries improve both metrics. Loop refinement benefits both attention patterns, but bidirectional queries at $T{=}4$ remain close to the encoder baseline in conditional consistency. At the same $T{=}4$, causal queries improve HED FID/SSIM from 8.83/80.64 to 7.66/84.33 and Depth FID/RMSE from 14.01/29.78 to 13.64/27.65. Thus, causal queries outperform bidirectional queries on both controls at both tested refinement depths. We hypothesize that the distinct predecessor sets imposed by causal masking provide a useful inductive bias for prefix learning. 

\noindent \textbf{Transformer Layers and Loop Steps.}
Table~\ref{tab:layer_loop_ablation} studies the allocation of Transformer layers $N$ and loop refinement steps $T$. With $N{=}3$ fixed, increasing $T$ from 1 to 4 improves HED FID from 8.97 to 7.66 and SSIM from 82.70 to 84.33 without introducing additional parameters, whereas increasing $T$ to 8 slightly degrades both metrics, indicating that the benefit of recurrent refinement is not monotonic. We further fix the effective depth at $N{\times}T{=}12$. The shared-loop configuration ($N{=}3$, $T{=}4$) achieves results comparable to a 12-layer one-pass adapter ($N{=}12$, $T{=}1$), while requiring only 11.7\% rather than 32.5\% additional parameters. These results show that recurrent refinement is a parameter-efficient alternative to a deep one-pass prefix learner.

\noindent \textbf{Efficiency.}
Table~\ref{tab:efficiency} reports practical costs on one NVIDIA L40S in addition to the parameter ratios in Table~\ref{tab:layer_loop_ablation}. Compared with the 1024-token EditAR prefix, LePA reduces training memory by 40\% and reaches 1.76$\times$ the training speed. Against the 256-token SCAR baseline, LePA has comparable training speed and end-to-end latency while using slightly less memory. The recurrent passes add little latency because the prefix learner runs only once before decoding, whereas the backbone generates the image tokens step by step. These results show that the prefix learner and recurrent refinement do not offset the memory benefit of compact prefilling. 

\section{Conclusion and Future Work}
\noindent \textbf{Conclusion.} We presented \textbf{LePA}, a learnable query prefix method for autoregressive image editing. 
Instead of directly using encoder tokens, LePA constructs semantic causal query prefixes from source-image and instruction features and refines them through shared-weight recurrence with adaptive exit weighting. 
The design applies to both next-token and next-set autoregressive paradigms without modifying backbone architectures. Across controllable generation benchmarks, LePA improves conditional consistency over prior prefilling methods in both paradigms, while also improving structure preservation, background reconstruction, and instruction adherence on PIE-Bench. 
We hope LePA provides a useful reference for learned conditioning interfaces in autoregressive generation. 

\noindent \textbf{Future Work.} Promising directions include: (1) replacing the fixed exit threshold with a learned, input-dependent halting policy to better balance quality and efficiency; (2) extending the query prefix framework to temporal domains such as video editing, where recurrent refinement may help model cross-frame consistency; and (3) integrating LePA with unified multimodal AR architectures that jointly handle understanding and generation. 



{
    \small
    \bibliographystyle{ieeenat_fullname}
    \bibliography{main}

@String{Computer = "{IEEE} Computer" }

@article{llamagen,
  title={Autoregressive Model Beats Diffusion: Llama for Scalable Image Generation},
  author={Sun, Peize and Jiang, Yi and Chen, Shoufa and Zhang, Shilong and Peng, Bingyue and Luo, Ping and Yuan, Zehuan},
  journal={arXiv preprint arXiv:2406.06525},
  year={2024}
}

@article{aim,
  title={Scalable Autoregressive Image Generation with Mamba},
  author={Li, Haopeng and Yang, Jinyue and Wang, Kexin and Qiu, Xuerui and Chou, Yuhong and Li, Xin and Li, Guoqi},
  journal={arXiv preprint arXiv:2408.12245},
  year={2024}
}

@article{ddpm,
  title={Denoising diffusion probabilistic models},
  author={Ho, Jonathan and Jain, Ajay and Abbeel, Pieter},
  journal={Advances in neural information processing systems},
  volume={33},
  pages={6840--6851},
  year={2020}
}

@inproceedings{ldm,
  title={High-resolution image synthesis with latent diffusion models},
  author={Rombach, Robin and Blattmann, Andreas and Lorenz, Dominik and Esser, Patrick and Ommer, Bj{\"o}rn},
  booktitle={Proceedings of the IEEE/CVF conference on computer vision and pattern recognition},
  pages={10684--10695},
  year={2022}
}

@article{sdxl,
  title={Sdxl: Improving latent diffusion models for high-resolution image synthesis},
  author={Podell, Dustin and English, Zion and Lacey, Kyle and Blattmann, Andreas and Dockhorn, Tim and M{\"u}ller, Jonas and Penna, Joe and Rombach, Robin},
  journal={arXiv preprint arXiv:2307.01952},
  year={2023}
}

@article{t5,
  title={Exploring the limits of transfer learning with a unified text-to-text transformer},
  author={Raffel, Colin and Shazeer, Noam and Roberts, Adam and Lee, Katherine and Narang, Sharan and Matena, Michael and Zhou, Yanqi and Li, Wei and Liu, Peter J},
  journal={Journal of machine learning research},
  volume={21},
  number={140},
  pages={1--67},
  year={2020}
}

@article{pan2025transfer,
  title={Transfer between modalities with metaqueries},
  author={Pan, Xichen and Shukla, Satya Narayan and Singh, Aashu and Zhao, Zhuokai and Mishra, Shlok Kumar and Wang, Jialiang and Xu, Zhiyang and Chen, Jiuhai and Li, Kunpeng and Juefei-Xu, Felix and others},
  journal={arXiv preprint arXiv:2504.06256},
  year={2025}
}

@inproceedings{dit,
  title={Scalable diffusion models with transformers},
  author={Peebles, William and Xie, Saining},
  booktitle={Proceedings of the IEEE/CVF International Conference on Computer Vision},
  pages={4195--4205},
  year={2023}
}

@inproceedings{esser2021taming,
  title={Taming transformers for high-resolution image synthesis},
  author={Esser, Patrick and Rombach, Robin and Ommer, Bjorn},
  booktitle={Proceedings of the IEEE/CVF conference on computer vision and pattern recognition},
  pages={12873--12883},
  year={2021}
}

@article{lumina-mgpt,
  title={Lumina-mGPT: Illuminate Flexible Photorealistic Text-to-Image Generation with Multimodal Generative Pretraining},
  author={Liu, Dongyang and Zhao, Shitian and Zhuo, Le and Lin, Weifeng and Qiao, Yu and Li, Hongsheng and Gao, Peng},
  journal={arXiv preprint arXiv:2408.02657},
  year={2024}
}

@inproceedings{controlnet,
  title={Adding conditional control to text-to-image diffusion models},
  author={Zhang, Lvmin and Rao, Anyi and Agrawala, Maneesh},
  booktitle={Proceedings of the IEEE/CVF International Conference on Computer Vision},
  pages={3836--3847},
  year={2023}
}

@inproceedings{t2i-adapter,
  title={T2i-adapter: Learning adapters to dig out more controllable ability for text-to-image diffusion models},
  author={Mou, Chong and Wang, Xintao and Xie, Liangbin and Wu, Yanze and Zhang, Jian and Qi, Zhongang and Shan, Ying},
  booktitle={Proceedings of the AAAI Conference on Artificial Intelligence},
  volume={38},
  number={5},
  pages={4296--4304},
  year={2024}
}

@article{unicontrol,
  title={Unicontrol: A unified diffusion model for controllable visual generation in the wild},
  author={Qin, Can and Zhang, Shu and Yu, Ning and Feng, Yihao and Yang, Xinyi and Zhou, Yingbo and Wang, Huan and Niebles, Juan Carlos and Xiong, Caiming and Savarese, Silvio and others},
  journal={arXiv preprint arXiv:2305.11147},
  year={2023}
}

@article{controlnet++,
  title={ControlNet++: Improving Conditional Controls with Efficient Consistency Feedback},
  author={Li, Ming and Yang, Taojiannan and Kuang, Huafeng and Wu, Jie and Wang, Zhaoning and Xiao, Xuefeng and Chen, Chen},
  journal={arXiv preprint arXiv:2404.07987},
  year={2024}
}

@article{controlvar,
  title={ControlVAR: Exploring Controllable Visual Autoregressive Modeling},
  author={Li, Xiang and Qiu, Kai and Chen, Hao and Kuen, Jason and Lin, Zhe and Singh, Rita and Raj, Bhiksha},
  journal={arXiv preprint arXiv:2406.09750},
  year={2024}
}

@article{dinov2,
  title={Dinov2: Learning robust visual features without supervision},
  author={Oquab, Maxime and Darcet, Timoth{\'e}e and Moutakanni, Th{\'e}o and Vo, Huy and Szafraniec, Marc and Khalidov, Vasil and Fernandez, Pierre and Haziza, Daniel and Massa, Francisco and El-Nouby, Alaaeldin and others},
  journal={arXiv preprint arXiv:2304.07193},
  year={2023}
}

@article{var,
  title={Visual autoregressive modeling: Scalable image generation via next-scale prediction},
  author={Tian, Keyu and Jiang, Yi and Yuan, Zehuan and Peng, Bingyue and Wang, Liwei},
  journal={arXiv preprint arXiv:2404.02905},
  year={2024}
}

@article{canny,
  title={A computational approach to edge detection},
  author={Canny, John},
  journal={IEEE Transactions on pattern analysis and machine intelligence},
  number={6},
  pages={679--698},
  year={1986},
  publisher={Ieee}
}

@article{open-magvit2,
  title={Open-MAGVIT2: An Open-Source Project Toward Democratizing Auto-regressive Visual Generation},
  author={Luo, Zhuoyan and Shi, Fengyuan and Ge, Yixiao and Yang, Yujiu and Wang, Limin and Shan, Ying},
  journal={arXiv preprint arXiv:2409.04410},
  year={2024}
}

@article{omnigen,
  title={Omnigen: Unified image generation},
  author={Xiao, Shitao and Wang, Yueze and Zhou, Junjie and Yuan, Huaying and Xing, Xingrun and Yan, Ruiran and Wang, Shuting and Huang, Tiejun and Liu, Zheng},
  journal={arXiv preprint arXiv:2409.11340},
  year={2024}
}

@article{li2024controlar,
  title={Controlar: Controllable image generation with autoregressive models},
  author={Li, Zongming and Cheng, Tianheng and Chen, Shoufa and Sun, Peize and Shen, Haocheng and Ran, Longjin and Chen, Xiaoxin and Liu, Wenyu and Wang, Xinggang},
  journal={arXiv preprint arXiv:2410.02705},
  year={2024}
}

@article{yao2024car,
  title={Car: Controllable autoregressive modeling for visual generation},
  author={Yao, Ziyu and Li, Jialin and Zhou, Yifeng and Liu, Yong and Jiang, Xi and Wang, Chengjie and Zheng, Feng and Zou, Yuexian and Li, Lei},
  journal={arXiv preprint arXiv:2410.04671},
  year={2024}
}

@article{ma2024star,
  title={Star: Scale-wise text-to-image generation via auto-regressive representations},
  author={Ma, Xiaoxiao and Zhou, Mohan and Liang, Tao and Bai, Yalong and Zhao, Tiejun and Chen, Huaian and Jin, Yi},
  journal={arXiv preprint arXiv:2406.10797},
  year={2024}
}

@article{tang2024hart,
  title={Hart: Efficient visual generation with hybrid autoregressive transformer},
  author={Tang, Haotian and Wu, Yecheng and Yang, Shang and Xie, Enze and Chen, Junsong and Chen, Junyu and Zhang, Zhuoyang and Cai, Han and Lu, Yao and Han, Song},
  journal={arXiv preprint arXiv:2410.10812},
  year={2024}
}

@inproceedings{han2025infinity,
  title={Infinity: Scaling bitwise autoregressive modeling for high-resolution image synthesis},
  author={Han, Jian and Liu, Jinlai and Jiang, Yi and Yan, Bin and Zhang, Yuqi and Yuan, Zehuan and Peng, Bingyue and Liu, Xiaobing},
  booktitle={Proceedings of the Computer Vision and Pattern Recognition Conference},
  pages={15733--15744},
  year={2025}
}

@misc{zhuang2025vargpt,
      title={VARGPT: Unified Understanding and Generation in a Visual Autoregressive Multimodal Large Language Model}, 
      author={Xianwei Zhuang and Yuxin Xie and Yufan Deng and Liming Liang and Jinghan Ru and Yuguo Yin and Yuexian Zou},
      year={2025},
      eprint={2501.12327},
      archivePrefix={arXiv},
      primaryClass={cs.CV},
      url={https://arxiv.org/abs/2501.12327}, 
}

@article{qu2025varsr,
  title={Visual Autoregressive Modeling for Image Super-Resolution},
  author={Qu, Yunpeng and Yuan, Kun and Hao, Jinhua and Zhao, Kai and Xie, Qizhi and Sun, Ming and Zhou, Chao},
  journal={arXiv preprint arXiv:2501.18993},
  year={2025}
}

@inproceedings{deng2009imagenet,
  title={Imagenet: A large-scale hierarchical image database},
  author={Deng, Jia and Dong, Wei and Socher, Richard and Li, Li-Jia and Li, Kai and Fei-Fei, Li},
  booktitle={2009 IEEE conference on computer vision and pattern recognition},
  pages={248--255},
  year={2009},
  organization={Ieee}
}

@article{heusel2017gans,
  title={Gans trained by a two time-scale update rule converge to a local nash equilibrium},
  author={Heusel, Martin and Ramsauer, Hubert and Unterthiner, Thomas and Nessler, Bernhard and Hochreiter, Sepp},
  journal={Advances in neural information processing systems},
  volume={30},
  year={2017}
}

@inproceedings{li2023blip2,
  title={Blip-2: Bootstrapping language-image pre-training with frozen image encoders and large language models},
  author={Li, Junnan and Li, Dongxu and Savarese, Silvio and Hoi, Steven},
  booktitle={International conference on machine learning},
  pages={19730--19742},
  year={2023},
  organization={PMLR}
}

@article{geiping2025scalingup,
  title={Scaling up test-time compute with latent reasoning: A recurrent depth approach},
  author={Geiping, Jonas and McLeish, Sean and Jain, Neel and Kirchenbauer, John and Singh, Siddharth and Bartoldson, Brian R and Kailkhura, Bhavya and Bhatele, Abhinav and Goldstein, Tom},
  journal={arXiv preprint arXiv:2502.05171},
  year={2025}
}

@article{liu2023llava,
  title={Visual instruction tuning},
  author={Liu, Haotian and Li, Chunyuan and Wu, Qingyang and Lee, Yong Jae},
  journal={Advances in neural information processing systems},
  volume={36},
  pages={34892--34916},
  year={2023}
}

@article{ge2023seed,
  title={Planting a seed of vision in large language model. arxiv 2023},
  author={Ge, Y and Ge, Y and Zeng, Z and Wang, X and Shan, Y},
  journal={arXiv preprint arXiv:2307.08041},
  volume={2},
  year={2023}
}

@article{alayrac2022flamingo,
  title={Flamingo: a visual language model for few-shot learning},
  author={Alayrac, Jean-Baptiste and Donahue, Jeff and Luc, Pauline and Miech, Antoine and Barr, Iain and Hasson, Yana and Lenc, Karel and Mensch, Arthur and Millican, Katherine and Reynolds, Malcolm and others},
  journal={Advances in neural information processing systems},
  volume={35},
  pages={23716--23736},
  year={2022}
}

@inproceedings{cha2024honeybee,
  title={Honeybee: Locality-enhanced projector for multimodal llm},
  author={Cha, Junbum and Kang, Wooyoung and Mun, Jonghwan and Roh, Byungseok},
  booktitle={Proceedings of the IEEE/CVF Conference on Computer Vision and Pattern Recognition},
  pages={13817--13827},
  year={2024}
}

@article{jeddi2026loopformer,
  title={LoopFormer: Elastic-Depth Looped Transformers for Latent Reasoning via Shortcut Modulation},
  author={Jeddi, Ahmadreza and Ciccone, Marco and Taati, Babak},
  journal={arXiv preprint arXiv:2602.11451},
  year={2026}
}

@article{zhu2025scalinglatent,
  title={Scaling latent reasoning via looped language models},
  author={Zhu, Rui-Jie and Wang, Zixuan and Hua, Kai and Zhang, Tianyu and Li, Ziniu and Que, Haoran and Wei, Boyi and Wen, Zixin and Yin, Fan and Xing, He and others},
  journal={arXiv preprint arXiv:2510.25741},
  year={2025}
}

@article{fan2024looped,
  title={Looped transformers for length generalization},
  author={Fan, Ying and Du, Yilun and Ramchandran, Kannan and Lee, Kangwook},
  journal={arXiv preprint arXiv:2409.15647},
  year={2024}
}

@article{dehghani2018universal,
  title={Universal transformers},
  author={Dehghani, Mostafa and Gouws, Stephan and Vinyals, Oriol and Uszkoreit, Jakob and Kaiser, {\L}ukasz},
  journal={arXiv preprint arXiv:1807.03819},
  year={2018}
}

@article{zhang2024ctrl,
  title={Ctrl-u: Robust conditional image generation via uncertainty-aware reward modeling},
  author={Zhang, Guiyu and Gao, Huan-ang and Jiang, Zijian and Zhao, Hao and Zheng, Zhedong},
  journal={arXiv preprint arXiv:2410.11236},
  year={2024}
}

@article{saunshi2025looptransformer,
  title={Reasoning with latent thoughts: On the power of looped transformers},
  author={Saunshi, Nikunj and Dikkala, Nishanth and Li, Zhiyuan and Kumar, Sanjiv and Reddi, Sashank J},
  journal={arXiv preprint arXiv:2502.17416},
  year={2025}
}

@article{jin2025semantic,
  title={Semantic Context Matters: Improving Conditioning for Autoregressive Models},
  author={Jin, Dongyang and Xu, Ryan and Zeng, Jianhao and Lan, Rui and Bai, Yancheng and Sun, Lei and Chu, Xiangxiang},
  journal={arXiv preprint arXiv:2511.14063},
  year={2025}
}

@article{van2017neural,
  title={Neural discrete representation learning},
  author={Van Den Oord, Aaron and Vinyals, Oriol and others},
  journal={Advances in neural information processing systems},
  volume={30},
  year={2017}
}

@inproceedings{mu2025editar,
  title={Editar: Unified conditional generation with autoregressive models},
  author={Mu, Jiteng and Vasconcelos, Nuno and Wang, Xiaolong},
  booktitle={Proceedings of the Computer Vision and Pattern Recognition Conference},
  pages={7899--7909},
  year={2025}
}

@article{ju2023direct,
  title={PnP Inversion: Boosting Diffusion-based Editing with 3 Lines of Code},
  author={Ju, Xuan and Zeng, Ailing and Bian, Yuxuan and Liu, Shaoteng and Xu, Qiang},
  journal={International Conference on Learning Representations ({ICLR})},
  year={2024}
}

@article{fu2023guiding,
  title={Guiding instruction-based image editing via multimodal large language models},
  author={Fu, Tsu-Jui and Hu, Wenze and Du, Xianzhi and Wang, William Yang and Yang, Yinfei and Gan, Zhe},
  journal={arXiv preprint arXiv:2309.17102},
  year={2023}
}

@article{prompt2prompt,
  title={Prompt-to-prompt image editing with cross attention control},
  author={Hertz, Amir and Mokady, Ron and Tenenbaum, Jay and Aberman, Kfir and Pritch, Yael and Cohen-Or, Daniel},
  journal={arXiv preprint arXiv:2208.01626},
  year={2022}
}

@article{xu2025scalar,
  title={Scalar: Scale-wise controllable visual autoregressive learning},
  author={Xu, Ryan and Jin, Dongyang and Bai, Yancheng and Lan, Rui and Duan, Xu and Sun, Lei and Chu, Xiangxiang},
  journal={arXiv preprint arXiv:2507.19946},
  year={2025}
}

@inproceedings{instructpix2pix,
  title={Instructpix2pix: Learning to follow image editing instructions},
  author={Brooks, Tim and Holynski, Aleksander and Efros, Alexei A},
  booktitle={Proceedings of the IEEE/CVF conference on computer vision and pattern recognition},
  pages={18392--18402},
  year={2023}
}

@article{ge2024seed,
  title={Seed-data-edit technical report: A hybrid dataset for instructional image editing},
  author={Ge, Yuying and Zhao, Sijie and Li, Chen and Ge, Yixiao and Shan, Ying},
  journal={arXiv preprint arXiv:2405.04007},
  year={2024}
}

@article{harmon,
  title={Harmonizing visual representations for unified multimodal understanding and generation},
  author={Wu, Size and Zhang, Wenwei and Xu, Lumin and Jin, Sheng and Wu, Zhonghua and Tao, Qingyi and Liu, Wentao and Li, Wei and Loy, Chen Change},
  journal={arXiv preprint arXiv:2503.21979},
  year={2025}
}

@article{unitok,
  title={Unitok: A unified tokenizer for visual generation and understanding},
  author={Ma, Chuofan and Jiang, Yi and Wu, Junfeng and Yang, Jihan and Yu, Xin and Yuan, Zehuan and Peng, Bingyue and Qi, Xiaojuan},
  journal={arXiv preprint arXiv:2502.20321},
  year={2025}
}

@article{blip3,
  title={Blip3-o: A family of fully open unified multimodal models-architecture, training and dataset},
  author={Chen, Jiuhai and Xu, Zhiyang and Pan, Xichen and Hu, Yushi and Qin, Can and Goldstein, Tom and Huang, Lifu and Zhou, Tianyi and Xie, Saining and Savarese, Silvio and others},
  journal={arXiv preprint arXiv:2505.09568},
  year={2025}
}

@article{xin2025lumina,
  title={Lumina-mgpt 2.0: Stand-alone autoregressive image modeling},
  author={Xin, Yi and Yan, Juncheng and Qin, Qi and Li, Zhen and Liu, Dongyang and Li, Shicheng and Huang, Victor Shea-Jay and Zhou, Yupeng and Zhang, Renrui and Zhuo, Le and others},
  journal={arXiv preprint arXiv:2507.17801},
  year={2025}
}

@article{ma2025towards,
  title={Towards Better \& Faster Autoregressive Image Generation: From the Perspective of Entropy},
  author={Ma, Xiaoxiao and Zhao, Feng and Ling, Pengyang and Qiu, Haibo and Wei, Zhixiang and Yu, Hu and Huang, Jie and Zeng, Zhixiong and Ma, Lin},
  journal={arXiv preprint arXiv:2510.09012},
  year={2025}
}

@article{ma2025stage,
  title={STAGE: Stable and Generalizable GRPO for Autoregressive Image Generation},
  author={Ma, Xiaoxiao and Qiu, Haibo and Zhang, Guohui and Zeng, Zhixiong and Yang, Siqi and Ma, Lin and Zhao, Feng},
  journal={arXiv preprint arXiv:2509.25027},
  year={2025}
}

@inproceedings{geng2024instructdiffusion,
  title={Instructdiffusion: A generalist modeling interface for vision tasks},
  author={Geng, Zigang and Yang, Binxin and Hang, Tiankai and Li, Chen and Gu, Shuyang and Zhang, Ting and Bao, Jianmin and Zhang, Zheng and Li, Houqiang and Hu, Han and others},
  booktitle={Proceedings of the IEEE/CVF Conference on computer vision and pattern recognition},
  pages={12709--12720},
  year={2024}
}

@article{graves2016adaptive,
  title={Adaptive computation time for recurrent neural networks},
  author={Graves, Alex},
  journal={arXiv preprint arXiv:1603.08983},
  year={2016}
}

@article{banino2021pondernet,
  title={Pondernet: Learning to ponder},
  author={Banino, Andrea and Balaguer, Jan and Blundell, Charles},
  journal={arXiv preprint arXiv:2107.05407},
  year={2021}
}

@inproceedings{sun2024emu,
  title={Emu: Generative pretraining in multimodality},
  author={Sun, Quan and Yu, Qiying and Cui, Yufeng and Zhang, Fan and Zhang, Xiaosong and Wang, Yueze and Gao, Hongcheng and Liu, Jingjing and Huang, Tiejun and Wang, Xinlong},
  booktitle={International conference on learning representations},
  volume={2024},
  pages={12352--12380},
  year={2024}
}

@article{wang2025selftok,
  title={Selftok: Discrete visual tokens of autoregression, by diffusion, and for reasoning},
  author={Wang, Bohan and Yue, Zhongqi and Zhang, Fengda and Chen, Shuo and Bi, Li'an and Zhang, Junzhe and Song, Xue and Chan, Kennard Yanting and Pan, Jiachun and Wu, Weijia and others},
  journal={arXiv preprint arXiv:2505.07538},
  year={2025}
}

@inproceedings{bachmann2025flextok,
  title={Flextok: Resampling images into 1d token sequences of flexible length},
  author={Bachmann, Roman and Allardice, Jesse and Mizrahi, David and Fini, Enrico and Kar, O{\u{g}}uzhan Fatih and Amirloo, Elmira and El-Nouby, Alaaeldin and Zamir, Amir and Dehghan, Afshin},
  booktitle={Forty-second International Conference on Machine Learning},
  year={2025}
}

@article{lan2019albert,
  title={Albert: A lite bert for self-supervised learning of language representations},
  author={Lan, Zhenzhong and Chen, Mingda and Goodman, Sebastian and Gimpel, Kevin and Sharma, Piyush and Soricut, Radu},
  journal={arXiv preprint arXiv:1909.11942},
  year={2019}
}

@inproceedings{giannou2023looped,
  title={Looped transformers as programmable computers},
  author={Giannou, Angeliki and Rajput, Shashank and Sohn, Jy-yong and Lee, Kangwook and Lee, Jason D and Papailiopoulos, Dimitris},
  booktitle={International Conference on Machine Learning},
  pages={11398--11442},
  year={2023},
  organization={PMLR}
}

@inproceedings{yang2024looped,
  title={Looped transformers are better at learning learning algorithms},
  author={Yang, Liu and Lee, Kangwook and Nowak, Robert and Papailiopoulos, Dimitris},
  booktitle={International conference on learning representations},
  volume={2024},
  pages={42195--42214},
  year={2024}
}

@inproceedings{jaegle2021perceiver,
  title={Perceiver: General perception with iterative attention},
  author={Jaegle, Andrew and Gimeno, Felix and Brock, Andy and Vinyals, Oriol and Zisserman, Andrew and Carreira, Joao},
  booktitle={International conference on machine learning},
  pages={4651--4664},
  year={2021},
  organization={PMLR}
}

@article{locatello2020object,
  title={Object-centric learning with slot attention},
  author={Locatello, Francesco and Weissenborn, Dirk and Unterthiner, Thomas and Mahendran, Aravindh and Heigold, Georg and Uszkoreit, Jakob and Dosovitskiy, Alexey and Kipf, Thomas},
  journal={Advances in neural information processing systems},
  volume={33},
  pages={11525--11538},
  year={2020}
}

@inproceedings{teerapittayanon2016branchynet,
  title={Branchynet: Fast inference via early exiting from deep neural networks},
  author={Teerapittayanon, Surat and McDanel, Bradley and Kung, Hsiang-Tsung},
  booktitle={2016 23rd international conference on pattern recognition (ICPR)},
  pages={2464--2469},
  year={2016},
  organization={IEEE}
}

@article{schuster2022confident,
  title={Confident adaptive language modeling},
  author={Schuster, Tal and Fisch, Adam and Gupta, Jai and Dehghani, Mostafa and Bahri, Dara and Tran, Vinh and Tay, Yi and Metzler, Donald},
  journal={Advances in Neural Information Processing Systems},
  volume={35},
  pages={17456--17472},
  year={2022}
}

@article{elbayad2019depth,
  title={Depth-adaptive transformer},
  author={Elbayad, Maha and Gu, Jiatao and Grave, Edouard and Auli, Michael},
  journal={arXiv preprint arXiv:1910.10073},
  year={2019}
}
}


\end{document}